\documentclass[letterpaper, 10pt, conference]{ieeeconf}

\IEEEoverridecommandlockouts
\usepackage{xcolor}

\usepackage{graphicx}
\usepackage{tikz}
\usetikzlibrary{arrows.meta}
\usepackage[outline]{contour}
\contourlength{1.2pt}
\definecolor{intforce}{HTML}{D55E00}
\definecolor{pinchforce}{HTML}{0072B2}
\usepackage{url}
\usepackage[utf8]{inputenc}
\usepackage{amsmath}
\usepackage{amssymb}
\usepackage{multirow}
\usepackage{booktabs}
\usepackage{makecell}
\usepackage{balance}       %
\usepackage{stfloats}      %
\makeatletter
\def\endfigure{\end@float}\def\endtable{\end@float}%
\makeatother

\usepackage[caption=false,font=footnotesize]{subfig}
\usepackage{textgreek}
\usepackage{cite}

\let\oldthebibliography\thebibliography
\renewcommand{\thebibliography}[1]{%
  \oldthebibliography{#1}%
  \footnotesize
  \setlength{\itemsep}{0pt}%
  \setlength{\parskip}{0pt}%
}

\newif\ifdraftmode
\draftmodefalse
\ifdraftmode
  \newcommand{\todo}[1]{\textcolor{red}{[#1]}}
\else
  \newcommand{\todo}[1]{}
\fi

\begin{document}

\title{PHABS: A Handheld Haptic Device for Force-Annotated Bimanual Teleoperation Data}

\author{Calvin Joyce$^{1,2}$, Vela Benedicto$^{2}$, Jake Honma$^{1}$, Thejo Tattala$^{1}$,\\
Florian Richter$^{3}$, Tania Morimoto$^{1}$, Ananya Rao$^{2}$, and Michael Yip$^{2}$%
\thanks{This work has been submitted to the IEEE for possible publication. Copyright may be transferred without notice, after which this version may no longer be accessible.}%
\thanks{\raggedright $^{1}$Department of Mechanical and Aerospace Engineering, $^{2}$Department of Electrical and Computer Engineering, University of California San Diego, La Jolla, CA 92093, USA. $^{3}$Artemis AI Labs, San Francisco, CA, USA. {\tt\small\{cajoyce, vbenedicto, jhonma, ttattala, tamorimoto, anr126, m1yip\}@ucsd.edu, florian@artemisailabs.com}}%
}
\maketitle
\thispagestyle{empty}
\pagestyle{empty}
\begin{abstract}

Robot foundation models can be fine-tuned on teleoperated demonstrations, and a demonstration records whatever force the operator applied. Most teleoperation interfaces return no force, so operators apply more force than the task needs. This extra force can break a fragile object, and even when it does not break, the extra force ends up in the training data. When two hands hold one object, what matters is the internal force between the hands, since too little lets the object slip and too much crushes it. Feedback of grip force or vibration at each hand cannot render this force between the hands, and existing interfaces that render each hand's full force vector are grounded to a table or worn on the body. PHABS (Portable Haptic Assisted Bimanual System) is a 1.94~kg handheld device that renders the grip force at each hand and the internal force between the hands. It is self-grounded, with each hand pushing against the other. In a study with ten operators and a simulated bimanual follower, feedback of the internal force lowered its median on a crushable vase from $5.81$ to $3.02$~N, and feedback of the grip force cut grip crushes of a fragile egg from $33\%$ to $6\%$ of trials. With its feedback, the recorded demonstrations held fragile objects with less force.
\end{abstract}

\section{Introduction}

Robot foundation models such as $\pi_0$~\cite{black2024pi0}, Gemini Robotics~\cite{team2025gemini}, and GR00T N1~\cite{bjorck2025gr00t} are adapted to new tasks by fine-tuning on teleoperated demonstrations, making their performance depend on the quality of those demonstrations. Large collections of real-robot demonstrations now exist~\cite{oxe2023, khazatsky2024droid, bu2025agibot}, and simulation~\cite{todorov2012mujoco, nasiriany2026robocasa365, peng2018simtoreal, mandlekar2023mimicgen, jiang2025dexmimicgen}, video of people's hands~\cite{kareer2025egomimic, hoque2026egodex, figure_gobig2025, onex_worldmodel2026} and handheld collectors~\cite{chi2024umi, wang2024dexcap} add more, but few of them record how hard the object was held. Most real demonstrations still come from VR pipelines~\cite{cheng2024opentv} or leader-follower arms~\cite{fu2024mobilealoha, wu2024gello, aldaco2024aloha}, and most return no force to the operator, who can then judge contact only by eye.

\begin{figure}[t]
    \centering
    \begin{tikzpicture}
    \node[anchor=south west,inner sep=0] (img) at (0,0) {\includegraphics[width=\linewidth]{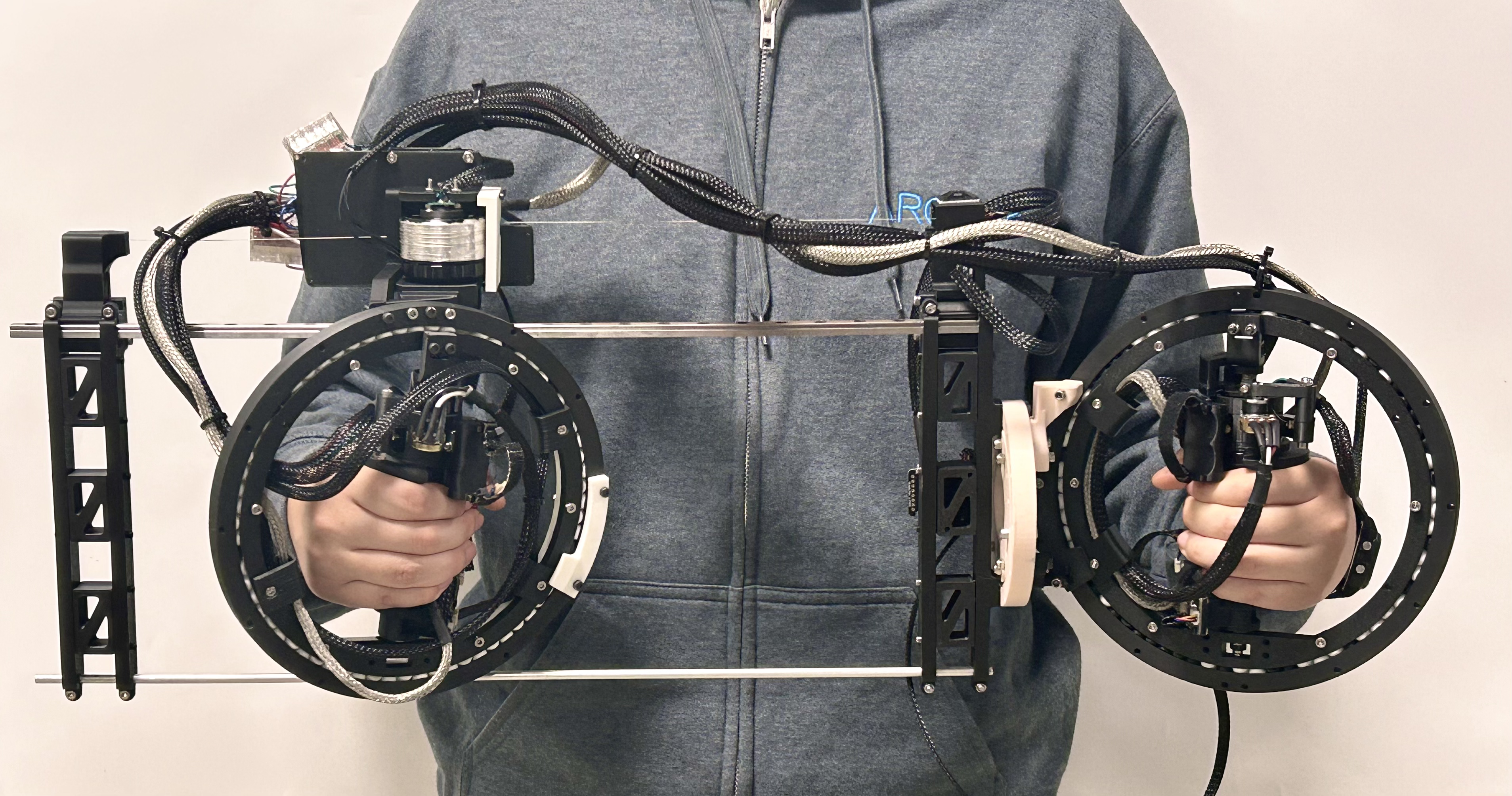}};
    \begin{scope}[x={(img.south east)},y={(img.north west)},line width=3pt]
    \draw[intforce,-{Latex[length=4.5mm,width=4.5mm]}] (0.44,0.584) -- (0.30,0.584);
    \draw[intforce,-{Latex[length=4.5mm,width=4.5mm]}] (0.56,0.584) -- (0.675,0.584);
    \draw[pinchforce,-{Latex[length=3.5mm,width=3.8mm]}] (0.31,0.40) -- (0.415,0.40);
    \draw[pinchforce,-{Latex[length=3.5mm,width=3.8mm]}] (0.80,0.44) -- (0.695,0.44);
    \node at (0.50,0.584) {\Large\contour{white}{$F^{\text{int}}$}};
    \node at (0.36,0.495) {\Large\contour{white}{$F_L^{\text{pinch}}$}};
    \node at (0.75,0.535) {\Large\contour{white}{$F_R^{\text{pinch}}$}};
    \end{scope}
    \end{tikzpicture}
    \caption{PHABS renders the grip force $F_i^{\text{pinch}}$ at each pincher's finger rest and the internal force $F^{\text{int}}$ between the hands, along the rail.
    }
    \label{fig:Cover}
\end{figure}

Robots with two arms often carry an object by squeezing it between the two arms, from a box lifted in a warehouse to a storage bin or a vase carried in a home. This squeeze is the internal force between the arms. With too little squeeze the object slips, and with too much it is dented or breaks~\cite{suomalainen2022survey}. An operator who cannot feel the squeeze applies more force than needed, and less consistently~\cite{wagner2002role,li2023immersive}. Every demonstration stores that force, including forces that would damage the object. A policy trained on them can learn it, whether it takes force as an input~\cite{yu2025forcevla, zhao2026fdvla} or not~\cite{li2023immersive}.

Haptic feedback during teleoperation raised data throughput by $6\%$ and the success of policies trained on the data by $11\%$~\cite{cuan2024leveraging}, but current devices trade weight and mobility against what they can show. Devices that render each hand's full force are grounded to a table or to a frame worn on the back~\cite{lenz2023bimanual, citron2026modpack}, so the operator either stays in place or wears the device. Lighter devices render grip force~\cite{prometheus} or vibration~\cite{kamijo2024learning, ding2024bunny} at each hand, and they cannot tell a squeeze from a lift. When two hands carry a bin, its weight pushes both hands down, while the squeeze pushes them apart. Grip force need not change when two grippers press an object between them, and a vibration has no direction. A vibration can signal the size of the squeeze~\cite{murphy2025antagonistic}, but as a cue on the skin rather than as a force between the hands. A squeeze is a pair of equal and opposite forces, so a self-grounded device, in which each hand pushes against the other instead of against a table or the body, can render it.

PHABS (Fig.~\ref{fig:Cover}), the Portable Haptic Assisted Bimanual System, is the first handheld device that actively renders a robot's internal force, in both directions, as a force between the operator's hands. It is made to be held rather than worn or mounted, and only a USB cable and a 12~V supply cable connect it, so an operator can pick it up and put it down between demonstrations. A hold-to-move clutch couples it to the robot only while pressed. Each hand holds a pincher, and the two pinchers share a rail. A motor on the rail pushes the pinchers together or apart to render the squeeze between the robot's grippers, and a motor in each pincher renders that gripper's grip force. The device renders only these forces, not the object's weight or the full force at each hand, which would take 14 or more actuated degrees of freedom and a device too heavy to hold. PHABS can be used to control a robot or to record demonstrations. This paper studies the second use, in which the force the operator feels is also stored with each demonstration as its force annotation.

Specifically, the paper contributions are:

\begin{enumerate}
    \item \textbf{A bimanual haptic device.} A handheld, self-grounded device that measures hand orientation, inter-hand separation, and grasp aperture, and renders the internal force between the hands alongside grip force at each hand. Both channels are characterized against a reference load cell.
    \item \textbf{A projection of the follower's forces.} The grippers' contact forces are split into an internal and an external force. The internal force along the inter-hand axis and the grip forces are rendered, and the external force, which a self-grounded device has no ground to react, is not.
    \item \textbf{Validation in a user study.} In a within-subjects study with ten participants and two simulated bimanual tasks with fragile objects, each force channel significantly lowered the force that users applied on the task built around it, the inter-hand channel on the vase and the pinch channel on the egg, and several times as many of their successful demonstrations stayed below half the force that crushes it.
\end{enumerate}

\section{Related Work}

PHABS builds on work that controls or displays the squeeze between two arms holding one object, and on work that gives operators force feedback while they record demonstrations.

\subsection{Interaction Forces in Bimanual Teleoperation}
Dual-arm controllers compute the internal force between two arms holding one object and regulate it on the robot~\cite{caccavale2008cooperative,erhart2013internal}, and impedance controllers track it~\cite{8678711}. World-grounded bimanual interfaces~\cite{lenz2023bimanual} and the body-grounded, backpack-mounted leader arms of ModPack~\cite{citron2026modpack} render the force at each hand through the leader arms' joints. Because each hand has its own ground, such an interface could also render the internal force alone, as equal and opposite forces at the two hands. The wearable CUFF~\cite{clark2019role} encodes end-effector contact force on the forearm, and vibration cues of a teleoperated robot's internal force lowered that force~\cite{murphy2025antagonistic}. Both are light, but they present the force as pressure or vibration on the skin rather than as a force between the hands. Haptic Links~\cite{strasnick2018hapticlinks} and ElastiLinks~\cite{wei2020elastilinks} join two handheld VR controllers with links that render the stiffness, resistance or impact of an object held in VR. A link that resists the hands' relative motion could approximate a squeeze that grows as the hands close, but not one that changes while the hands are still, as when the object slips or the robot lags behind the command. Together, these systems show that the internal force can be regulated on a robot and displayed to an operator, and that a link between the hands is a light way to put a force between them.

\subsection{Force Feedback for Demonstration Collection}
When demonstrations are collected for robot learning, haptic feedback improves their throughput, quality and policy success~\cite{cuan2024leveraging,hapcompass}, and it also changes the forces they record. In a pick-and-place task, fingertip and palm force feedback lowered the forces that demonstrators applied and made them vary less, and agents trained to imitate those demonstrations showed the same benefit~\cite{li2023immersive}. In single-arm teleoperation, gripper force feedback lowered the grip force that users applied to an egg by $36\%$~\cite{prometheus}. Both studies concerned the force of a single hand or gripper. ForceMimic~\cite{liu2025forcemimic} records the force with a handheld tool applied directly to the object, without a robot, and renders no force to the operator. The feedback in collection systems ranges from VR-controller vibration~\cite{kamijo2024learning,cuan2024leveraging} and vibrotactile cues~\cite{ding2024bunny} to kinesthetic feedback through joint-matched leaders~\cite{adachi2018,liu2025factr} and lower-cost feedback through a joystick~\cite{echo}. In each, the rendered signal belongs to one hand, gripper or fingertip, or, with two grounded leader arms~\cite{liu2025factr}, mixes the internal force with the external force.

In summary, controllers regulate the internal force without displaying it, grounded interfaces could display it but tie the operator to a table or a worn frame, and lighter interfaces and collection systems render signals that belong to one hand, or a stiffness rather than the robot's force. PHABS is self-grounded and actively renders the internal force, in both directions, between two handheld pinchers, alongside each hand's grip force.

\section{System Design}
\label{sec:system}

\begin{figure*}[!tb]
    \centering
    \includegraphics[width=0.98\textwidth]{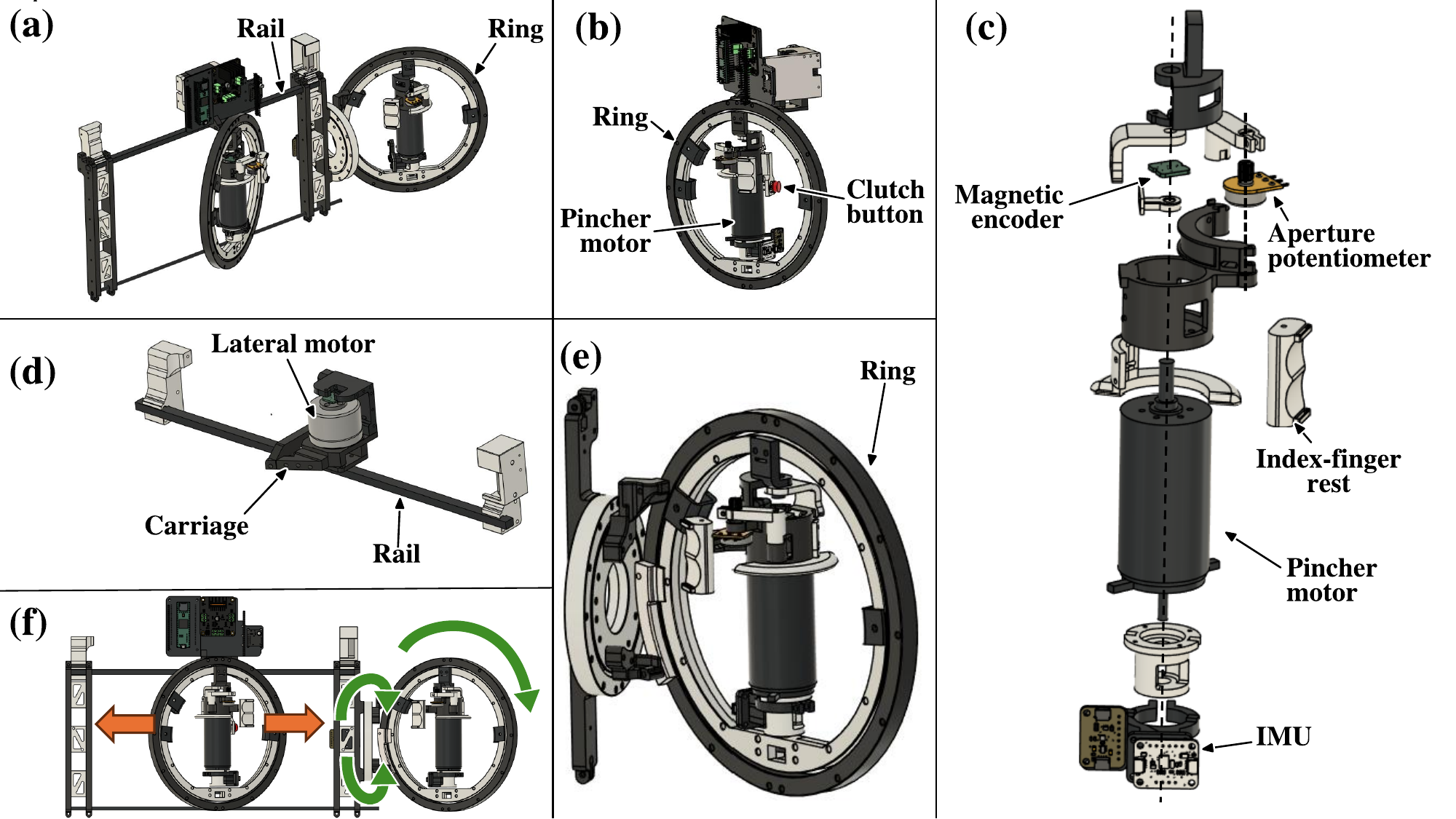}
    \caption{PHABS hardware. (a)~Full assembly. (b)~Sliding (right-hand) pincher inside its ring. (c)~Exploded pincher. (d)~Rail and carriage with the lateral motor and capstan. (e)~Fixed (left-hand) pincher inside its ring. (f)~Degrees of freedom, front view. The lateral motor (orange) drives the carriage along the rail, and each pincher rotates freely in its gimbals (green).}
    \label{fig:mech_design}
\end{figure*}

The design of PHABS follows six requirements.
\begin{enumerate}\setlength{\itemsep}{0pt}\setlength{\parskip}{0pt}
\renewcommand{\labelenumi}{R\arabic{enumi}.}
\item Self-grounding, with every rendered force reacted by the operator's hands, at a mass light enough to hold.
\item The internal force between the hands rendered in both directions.
\item Each gripper's grip force rendered at its hand over the few newtons of fingertip grasping~\cite{wheat2004human}, with variability below what the fingertips can discriminate.
\item Sensing of each hand's orientation and aperture and of the hands' separation.
\item A range of hand separation comfortable for a person.
\item A control loop fast enough for haptic feedback.
\end{enumerate}
PHABS (Fig.~\ref{fig:mech_design}(a, f)) meets R1 and R2 with an inter-hand channel between the two pincher assemblies and R3 with a pinch channel at each hand, both driven through capstan cable drives with little backlash or friction (Fig.~\ref{fig:mech_design}(b, d)).

\subsection{Pincher Assembly}

Each pincher has a capstan-driven pinch mechanism based on the Force Dimension ``omega.7'' end-effector geometry~\cite{omega7}. A maxon RE~36 graphite-brush DC motor drives it (Fig.~\ref{fig:mech_design}(c)), whose ironless winding gives torque without cogging. The cable runs from a $3.25$~mm-radius drive capstan onto a $25.8$~mm-radius output sector, a $7.94{:}1$ transmission ratio. The motor's $89.8$~mN$\cdot$m of continuous torque thus becomes $0.71$~N$\cdot$m at the output, a theoretical continuous pinch force of $27.6$~N, more than five times the render limit set below.

Fingertip grasping forces are a few newtons~\cite{wheat2004human}. The host software therefore sets the render limit to $F^{\max}_{\text{pinch}} = 5.0$~N for operator comfort and safety. A communication watchdog ramps the rendered force to zero if contact with the host is lost. An integrated potentiometer measures the aperture over $[0,20]$~mm.

\subsection{Inter-Hand Mechanism}

The inter-hand channel acts along the rail between the two pinchers. The left pincher assembly is fixed to the rail, and the right one slides on a linear-bearing carriage (Fig.~\ref{fig:mech_design}(b, d)). The lateral motor, a T-Motor GB36-2 gimbal motor, drives the carriage through a linear capstan transmission, with the cable wound directly on the motor's $21.25$~mm-radius housing and no gearbox, which keeps the carriage smooth and backdrivable. The channel has a theoretical maximum force of $16.9$~N, several times the render limit, over $230$~mm of travel, which spans hand separations of $280$ to $510$~mm (R5). The operator sets the separation, which the rail encoder measures. The motor pushes the two pinchers apart when the follower's grippers squeeze the object and draws them together when they pull it apart.

Because both pinchers are mounted on one rail, the motor's force on the sliding pincher is reacted through the fixed pincher by the operator's other hand, so PHABS is self-grounded. The two hands feel equal and opposite forces, as when they squeeze an object between them.

In practice, the motor driver's output limits the inter-hand channel to $8.3$~N, and the host software sets its render limit to $F^{\max}_{\text{int}} = 5.0$~N, as for the pinch channel.

\subsection{Electronics and Sensing}
\label{sec:electronics}

For R4, each pincher assembly carries an inertial measurement unit (IMU), a magnetic encoder on its wrist-flexion gimbal axis, and an aperture potentiometer. A central IMU on the device's main body, between the pinchers, gives the device frame (Table~\ref{tab:system_spec}). Each pincher IMU is mounted just below the pincher motor, where the motor's permanent magnets make a field far stronger than Earth's, so all IMUs run magnetometer-free fusion. Heading is re-referenced to the central IMU at every engagement of the hold-to-move clutch (Section~\ref{sec:device_to_robot_mapping}), so its drift never spans more than one engagement. An L298N H-bridge drives the pincher motors, and a DRV8313 under field-oriented control drives the lateral motor. Separation is computed from the rail encoder angle and corrected toward the reading of a time-of-flight (ToF) distance sensor with a $30$~s time constant.

Only vertical position is estimated from the IMUs, by double integration with zero-velocity updates. Horizontal position is not estimated, since a $0.6^\circ$ tilt error would drift it by $20$~cm in $2$~s. The vertical estimate also drifts, and the operator corrects it by watching the follower.

\subsection{Force-Rendering Characterization}
\label{sec:characterization}

\begin{figure}[!tb]
    \centering
    \includegraphics[width=\linewidth]{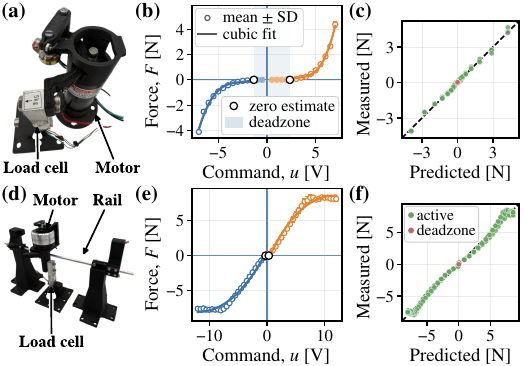}
    \caption{Force-rendering characterization. (a--c)~Pinch channel; (d--f)~inter-hand channel. (a, d)~Test setups. (b, e)~Force against command voltage~$u$, mean $\pm$ SD over three trials, with per-direction cubic fits and deadzone. (c, f)~Measured against predicted force.}
    \label{fig:force_characterization}
\end{figure}

Force is commanded open-loop as a motor voltage, since the drivers have no current sensing. Torque is proportional to current, and in a nearly static hold the back-EMF is small and current follows voltage. The map is still nonlinear, because friction in the capstan and cable creates a deadzone and a difference between directions, and the winding's resistance rises as it heats. Each channel was measured against a reference load cell at 25 command voltages in both directions, over three trials separated by 20--45~min cooldowns that returned the windings to room temperature (Fig.~\ref{fig:force_characterization}). A monotonic cubic fit per direction, with a deadzone around zero, gives the force each command produces. The fit predicts the measured force with a root-mean-square error of $0.127$~N (mean absolute error $0.094$~N) on the pinch channel and $0.422$~N ($0.345$~N) on the inter-hand channel (Fig.~\ref{fig:force_characterization}(c, f)).

The monotonic fit has a single-valued inverse, through which the study device rendered force. The smallest force measured above the deadzone was $0.08$~N for the pinch channel and $0.29$~N for the inter-hand channel. Repeating a command gave a slightly different force each time, with a standard deviation across the three trials of $0.031$--$0.062$~N for the pinch channel and $0.115$--$0.181$~N for the inter-hand channel. For the pinch channel, this variation is smaller than the fingertip's just-noticeable difference (JND), the smallest change in force a person can detect, which is $0.163$~N at $1.0$~N and $0.252$~N at $1.6$~N, about $16\%$ of the force~\cite{wheat2004human}. The operator is therefore unlikely to notice it, although these JNDs were measured for force along the skin rather than into it.%

\begin{table}[!tb]
\caption{PHABS Hardware Specifications}
\label{tab:system_spec}
\centering
\footnotesize
\begin{tabular}{llp{3.55cm}}
\toprule
\textbf{Category} & \textbf{Parameter} & \textbf{Specification} \\
\midrule
System
& Microcontroller & Teensy 4.1, 12 V, USB serial \\
\midrule
\multirow{3}{*}{\makecell[l]{Pinch\\Channel}}
& Motor & maxon RE 36, 70 W \\
& Meas.\ peak force & $+25.1$ / $-18.1$~N \\
& Render limit & 5.0 N per hand \\
\midrule
\multirow{3}{*}{\makecell[l]{Inter-hand\\Channel}}
& Motor & T-Motor GB36-2 \\
& Meas.\ peak force & $+8.3$ / $-7.8$~N\\
& Render limit & 5.0 N \\
\midrule
\multirow{4}{*}{Sensing}
& Orientation & 3$\times$ BNO055 \\
& Encoders & 3$\times$ AS5048B, 14-bit \\
& Aperture & 2$\times$ 10 k$\Omega$ potentiometer \\
& Separation & Encoder + ToF, 280--510 mm \\
\midrule
\multirow{2}{*}{Physical}
& Dimensions & 606~mm $\times$ 297~mm $\times$ 156~mm \\
& Mass & 1.94~kg \\
\bottomrule
\end{tabular}
\end{table}

Table~\ref{tab:system_spec} summarizes the design. Each channel's measured peak force is above its $5.0$~N render limit (R2, R3), the sensors cover R4, the rail's travel gives the separation range of R5, and the host runs the control loop and sends force commands at $500$~Hz (R6).

\section{Bilateral Teleoperation Framework}
\label{sec:pipeline}

PHABS leads a simulated follower (Section~\ref{sec:logging}).
Index $i \in \{L, R\}$ denotes the left or right side. Lowercase $\mathbf{f}$ is a force at the follower and uppercase $F$ a force rendered by the device. Besides naming the force, superscripts name the
frame or the instant: $(\cdot)^{\text{dev}}$ is expressed in the device frame,
$(\cdot)^{r}$ in the follower's world frame, $(\cdot)^{0}$ is the value latched at clutch
engagement, and $(\cdot)^{\text{cmd}}$ is the value commanded to the follower.
Each gripper holds the object between two fingers. The grip force $f_i^{\text{grip}}$ is how hard the two fingers of gripper $i$ press on the object. Their forces are equal and opposite, so the grip force does not move the object and does not appear in the contact force $\mathbf{f}_i$, the total force that the object and the environment exert on gripper $i$. When both grippers hold one object, their contact forces split into two parts. The external force is the part that pushes both grippers the same way, and it supports the object's weight and accelerates it. The internal force $f^{\text{int}}$ is the part that pushes them in opposite directions along the inter-hand axis $\hat{\mathbf{u}}$ (Section~\ref{sec:device_to_robot_mapping}), and it is the squeeze that holds the object between them. A vase held still pushes both grippers down with its weight, which is external, and pushes them apart in reaction to the squeeze, which is internal.

\subsection{Device-to-Follower Mapping}
\label{sec:device_to_robot_mapping}
Each pincher provides orientation $\mathbf{R}_i^{\text{dev}}$, the rail
provides the inter-hand separation $s$, and the IMUs provide vertical displacement $h$.
On engagement of a hold-to-move clutch, the device origin
$(\mathbf{R}_i^0, s^0, h^0)$ and gripper origin $(\mathbf{p}_i^0,
\mathbf{R}_i^{r,0})$ are latched and relative motion is applied,
\begin{align}
    \mathbf{R}_i^{\text{cmd}} &= \mathbf{R}_i^{\text{dev}}
    \left(\mathbf{R}_i^{0}\right)^{\!\top} \mathbf{R}_i^{r,0},
    \nonumber\\
    \mathbf{p}_i^{\text{cmd}} &= \mathbf{p}_i^{0}
    + \kappa\,(h - h^0)\,\hat{\mathbf{z}}
    + \tfrac{\sigma_i}{2}\,(s - s^0)\,\hat{\mathbf{u}},
    \label{eq:posmap}
\end{align}
where $\hat{\mathbf{u}}$ is the inter-hand axis, the fixed world direction onto which the device rail maps (from the left to the right gripper, along $x$), $\sigma_L=-1$ and $\sigma_R=+1$ split a change in separation equally between the grippers, $\hat{\mathbf{z}}$ is the vertical unit vector, and $\kappa=1.5$ scales vertical motion. No other translation is commanded. The line between the grippers therefore stays on $\hat{\mathbf{u}}$, which also defines the internal force. Releasing the clutch holds the follower in place. Aperture maps linearly to a normalized gripper command. A fixed rotation, omitted from~\eqref{eq:posmap}, takes the device frame, whose vertical axis is $y$, to the follower's world frame, whose vertical axis is $z$.

\subsection{Follower-to-Device Force Rendering}
\label{sec:rendering}
Each gripper's wrench $\mathbf{w}_i$ and grip force are read from the simulator's contact solver.

With the grip force $f_i^{\text{grip}}$ computed as the sum, over its two fingers, of each finger's contact force projected onto that finger's opening direction, each pincher renders
\begin{equation}
    F_i^{\text{pinch}} = \mathrm{sat}_{[0,\,F^{\max}_{\text{pinch}}]}
    \left(\beta_{\text{pinch}}\,\gamma_{\text{pinch}}\,f_i^{\text{grip}}\right),
    \label{eq:pinchrender}
\end{equation}
where $\mathrm{sat}_{[a,b]}(x) = \min(\max(x,a),b)$ clamps $x$ to the interval $[a,b]$, $\beta_{\text{pinch}}$ is the channel gain carrying follower newtons to
device newtons and $\gamma_{\text{pinch}}$ a per-task gain.

The contact forces $\mathbf{f}_i$ are the translational parts of $\mathbf{w}_i$. Projecting half their difference onto $\hat{\mathbf{u}}$~\cite{caccavale2008cooperative,8678711} gives
\begin{equation}
    f^{\text{int}} = \tfrac{1}{2}(\mathbf{f}_R - \mathbf{f}_L)\cdot
    \hat{\mathbf{u}},
    \label{eq:fint}
\end{equation}
which is the internal force per gripper. In a pure squeeze, the object pushes the grippers with $\pm f\hat{\mathbf{u}}$, and $f^{\text{int}} = f$ is the force each gripper applies to the object. It is positive when the grippers squeeze the object and negative when they pull it apart. The external force pushes both grippers the same way and cancels in the difference. Only the part that the grippers share equally cancels, so an external force along $\hat{\mathbf{u}}$ carried by one gripper, as when one gripper alone carries the egg and accelerates it along $\hat{\mathbf{u}}$, also enters $f^{\text{int}}$ and is rendered with it. The rest of the external force is not rendered, since a self-grounded device has no ground to react it.
The inter-hand channel renders
\begin{equation}
    F^{\text{int}} = \mathrm{sat}_{[-F^{\max}_{\text{int}},\,
    F^{\max}_{\text{int}}]}\left(\beta_{\text{int}}\,\gamma_{\text{int}}\,f^{\text{int}}\right).
    \label{eq:intrender}
\end{equation}
The per-task gains $\gamma$ scale an object's forces into the range below the render limit (Section~\ref{sec:tasks}). Until both grippers touch the object (contact force above $0.3$~N each), the inter-hand channel renders at half gain. Both channels pass through a five-sample median, a $20$~ms low-pass filter, and a $150$~N/s slew limit, about $25$~ms of delay in total. They render only while the clutch is held and ramp in over $0.3$~s after each engagement.

\section{Simulated Bimanual Tasks}
\label{sec:tasks}

\subsection{Simulation Environment}
\label{sec:logging}
The follower is a pair of parallel grippers that float freely in place of two arms. It is simulated in MuJoCo at a $2$~ms timestep and shown to the operator on a monitor. Each gripper and its jaws are moved by position servos ($400$~N/m), and the contact and grip forces grow as the commanded separation or aperture passes contact. In both tasks each gripper keeps its start orientation, overriding $\mathbf{R}_i^{\text{cmd}}$ in~\eqref{eq:posmap}, and on the vase the jaws stay closed. The operator therefore commands only $s$ and $h$, plus the aperture on the egg. Each demonstration is stored in HDF5 at the $500$~Hz control rate. It records the raw device state, streamed at $100$~Hz, the commanded and actual gripper poses and openings, the object's pose, each gripper's contact wrench and grip force, and each channel's force both as computed from the contact forces and as commanded to the device, which is zero for a channel that is off. The computed force is the force annotation and is recorded the same way in every condition.

\subsection{Tasks}

\begin{figure}[!tb]
    \centering
    \subfloat[Vase lift.\label{fig:sim_vase}]{\begin{tikzpicture}
    \node[anchor=south west,inner sep=0] (img) at (0,0) {\includegraphics[width=0.48\linewidth]{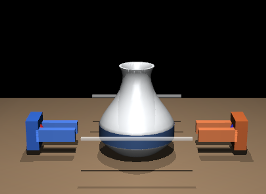}};
    \begin{scope}[x={(img.south east)},y={(img.north west)}]
    \draw[black!85,line width=3.6pt,-{Latex[length=4.1mm,width=4.3mm]}] (0.25,0.29) -- (0.445,0.29);
    \draw[intforce,line width=2.6pt,-{Latex[length=3.5mm,width=3.6mm]}] (0.25,0.29) -- (0.445,0.29);
    \draw[black!85,line width=3.6pt,-{Latex[length=4.1mm,width=4.3mm]}] (0.75,0.29) -- (0.555,0.29);
    \draw[intforce,line width=2.6pt,-{Latex[length=3.5mm,width=3.6mm]}] (0.75,0.29) -- (0.555,0.29);
    \node at (0.50,0.47) {\Large\contour{white}{$f^{\text{int}}$}};
    \end{scope}
    \end{tikzpicture}}%
    \hfill
    \subfloat[Egg hand-off.\label{fig:sim_egg}]{\begin{tikzpicture}
    \node[anchor=south west,inner sep=0] (img) at (0,0) {\includegraphics[width=0.48\linewidth]{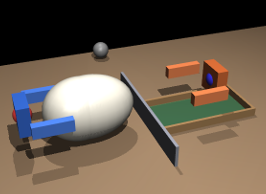}};
    \begin{scope}[x={(img.south east)},y={(img.north west)}]
    \draw[black!85,line width=3.6pt,-{Latex[length=4.1mm,width=4.3mm]}] (0.114,0.851) -- (0.185,0.533);
    \draw[pinchforce,line width=2.6pt,-{Latex[length=3.5mm,width=3.6mm]}] (0.114,0.851) -- (0.185,0.533);
    \draw[black!85,line width=3.6pt,-{Latex[length=4.1mm,width=4.3mm]}] (0.313,0.067) -- (0.238,0.385);
    \draw[pinchforce,line width=2.6pt,-{Latex[length=3.5mm,width=3.6mm]}] (0.313,0.067) -- (0.238,0.385);
    \node at (0.30,0.83) {\Large\contour{white}{$f_L^{\text{grip}}$}};
    \end{scope}
    \end{tikzpicture}}
    \caption{Simulation tasks. (a)~The vase is held only by squeezing it between the two grippers and lifted past the marked line. (b)~The left gripper lifts the egg over the wall and passes it to the right gripper. Arrows mark the internal force $f^{\text{int}}$ in (a) and the left gripper's grip force $f_L^{\text{grip}}$ in (b).}
    \label{fig:sim_tasks}
\end{figure}

Each task places its two grasp points on the inter-hand axis and needs less than the rail's $230$~mm of travel. Each trial begins with the grippers at the object (Fig.~\ref{fig:sim_tasks}).

\subsubsection{Vase lift} The grippers lift a crushable $0.3$~kg vase $50$~mm off the table and hold it only by squeezing it between them. Below about $1.47$~N of internal force, friction ($\mu = 1$) at the two contacts cannot carry its weight and the vase slides out. Above $9.00$~N for $50$~ms, it is crushed.

\subsubsection{Egg hand-off} The left gripper lifts a fragile egg over a $30$~mm wall
and passes it to the right gripper. The egg is crushed in two ways, each only if sustained for at least $50$~ms. A grip crush occurs when the mean grip force of the two grippers exceeds $2.05$~N. A press crush occurs when the two grippers press it with an internal force above $3.00$~N.

In the study $\beta_{\text{pinch}} = \beta_{\text{int}} = 1$. On the egg hand-off, $\gamma_{\text{pinch}} = 2.2$ and $\gamma_{\text{int}} = 1.65$ place the egg's grip and press crush forces near the render limit. A gripper holding the egg alone reaches the render limit at $2.3$~N, below the $4.1$~N that crushes the egg. On the vase lift both gains are $1$, and any internal force between $5.0$~N and the $9.0$~N crush force is rendered as $5.0$~N.

\section{User Study}
\label{sec:userstudy}

\subsection{Protocol}
Ten participants (five women and five men, aged 19--25, two with previous teleoperation experience) took part, each after giving informed consent.

Each participant ran five blocks, and each block was one task of Section~\ref{sec:tasks} under one feedback condition. The vase lift loads only the inter-hand channel, so it was run with no feedback (N) and with inter-hand feedback only (I). The egg hand-off was run with no feedback (N), with pinch feedback only (P), and with both channels (B). A channel that was off rendered no force, so in N the operator felt no force from either motor. Every recorded trial is one demonstration, logged with the data listed in Section~\ref{sec:logging}.

Before the first block, the experimenter showed each participant how to hold the pinchers, use the clutch, and move the follower. Before each task, the experimenter explained the goal and told participants to avoid crushing the object, which turned red when crushed. The screen showed no force. Each block began with one practice attempt followed by recorded trials, usually five, with the simulation reset between trials. The order of the five blocks differed for every participant, and each block came first for two participants. After discarding recordings in which nothing touched or moved the object, the last five trials of each block were analyzed. In three blocks, one trial was missed while running the session, which left four. This left 247 demonstrations, 50 in two conditions and 49 in the other three. After each block, participants completed the NASA Task Load Index (NASA-TLX), a set of task-specific ratings, and the System Usability Scale.

\subsection{Force and Outcome Measures}

Each demonstration is reduced to the measures below, which Section~\ref{sec:results} compares across conditions. They are computed from the recorded force annotation over the frames in which the clutch was held. On the vase, the force is the magnitude of the internal force, $|f^{\text{int}}|$ from~\eqref{eq:fint}. On the egg, it is the two grippers' mean grip force, the quantity the grip-crush rule uses, except where a measure below names another force. The hold is the part of a trial in which the object is held, the frames in which both grippers touch the vase (above $0.3$~N each) or either gripper grips the egg (above $0.2$~N). Nine egg trials held the egg for under $0.5$~s, because it was crushed as soon as it was squeezed or the trial was not completed, and have no hold measures.
\begin{itemize}\setlength{\itemsep}{0pt}
\item \textit{Outcome.} The vase lifts when it rises $50$~mm, and the egg hand-off is reached when both grippers grip it with more than $0.2$~N each before any grip crush. A trial succeeds when it lifts the vase or reaches the hand-off without a crush (Section~\ref{sec:tasks}).
\item \textit{Force level.} On the vase, the median internal force over the hold and the share of the hold above the render limit. On the egg, the median of the larger gripper's grip force over all frames in which it exceeds $0.05$~N.
\item \textit{Peak force.} The maximum internal force over all clutch-held frames, on both tasks.
\item \textit{Force margin.} The 95th percentile of the force over the hold, as a fraction of the crush force.
\item \textit{Variability.} The standard deviation of the force over the hold.
\item \textit{Profile.} The force against the share of the hold that has passed.
\end{itemize}
Each measure is summarized as a participant's median over trials and compared across participants by a Wilcoxon signed-rank test, with force levels, peaks, and standard deviations on a log scale. Outcomes are compared by permuting conditions among each participant's trials. An effect is called significant when its $p$ value stays below $0.05$ after Holm correction within each task and pair of conditions over the measures reported here, applied separately to force measures, outcomes, and questionnaire scores. Uncorrected $p$ values are given only for significant effects.

\begin{figure*}[!tb]
    \centering
    \includegraphics[width=\linewidth]{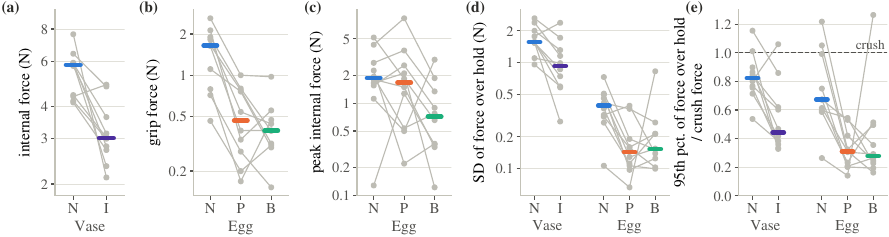}
    \caption{User study results. N, no feedback; I, inter-hand feedback; P, pinch feedback; B, both channels. Markers are participants' medians across trials, bars are medians across participants, and gray lines follow each participant. (a)~Internal force on the vase. (b)~Egg grip force. (c)~Peak internal force on the egg. (d)~Standard deviation of the force over the hold. (e)~Its 95th percentile as a fraction of the crush force (dashed line). (a)--(d) use log axes.}
    \label{fig:study}
\end{figure*}

\subsection{Results}
\label{sec:results}

The 247 demonstrations amount to $35$~min of teleoperation with the clutch held. The control loop's median cycle time was $2.00$~ms, and its $99$th percentile was $2.77$~ms. In 99\% of the frames in which both grippers touched the object, the line between them stayed within $2.6^\circ$ of $\hat{\mathbf{u}}$ on the vase and $5^\circ$ on the egg.

\subsubsection{Vase lift} Inter-hand feedback lowered the internal force from a median of $5.81$ to $3.02$~N (Fig.~\ref{fig:study}(a)). It also lowered the share of the hold above the $5.0$~N render limit from $43\%$ to $10\%$ (each participant's trials pooled; Fig.~\ref{fig:profiles}(a)). In each case, $9$ of $10$ participants were lower ($p = 0.004$). Nearly every trial lifted the vase ($96\%$ and $98\%$). Crushes fell from $30\%$ to $20\%$, but not significantly.

\subsubsection{Egg hand-off} Pinch feedback lowered grip force from a median of $1.65$~N without feedback to $0.47$~N, lower in all $10$ participants ($p = 0.002$; Fig.~\ref{fig:study}(b)). Grip crushes fell from $33\%$ to $6\%$ of trials ($p < 0.001$). Hand-offs did not change significantly ($71\%$ and $62\%$ of trials). Participants' rated awareness of their grip force rose from $1$ to $5.5$ of $10$ with pinch feedback and with both channels ($9/10$, $p = 0.008$ and $0.004$), and no workload, usability or other rating differed significantly.

\subsubsection{Adding the inter-hand channel} %
On the egg hand-off with both channels, press crushes fell to $2\%$ of trials, from $18\%$ without feedback ($p = 0.009$) and from $10\%$ with pinch feedback alone, which was not significant. Press crushes happen almost only after the hand-off, and the hand-off was reached less often with both channels, in $39\%$ of trials against $62\%$ with pinch feedback alone ($p = 0.011$) and $71\%$ without feedback ($p = 0.001$). Grip crushes rose from $6\%$ with pinch feedback alone to $27\%$~($p = 0.006$). The peak internal force did not differ significantly from pinch feedback alone (a median of $0.71$~N against $1.67$~N; Fig.~\ref{fig:study}(c)).

\begin{figure}[!tb]
    \centering
    \includegraphics[width=\linewidth]{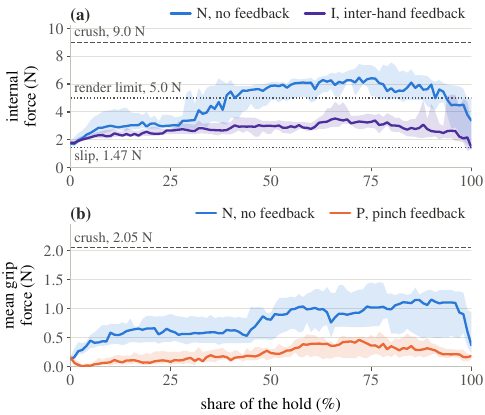}
    \caption{Force against the share of the hold that has passed. Lines are the median across participants of each participant's median profile, with interquartile bands. (a)~Internal force on the vase. (b)~Mean grip force on the egg, without feedback and with pinch feedback.}
    \label{fig:profiles}
\end{figure}

\subsubsection{Force in the recorded demonstrations} The 95th-percentile force fell from $0.82$ to $0.44$ of the crush force on the vase ($9/10$, $p = 0.014$). On the egg it fell from $0.67$ to $0.31$ with pinch feedback ($10/10$, $p = 0.002$) and to $0.28$ with both channels ($9/10$, not significant; Fig.~\ref{fig:study}(e)). Without feedback, the internal force on the vase climbed past the render limit and peaked at $6.5$~N, while with inter-hand feedback it stayed between $2.3$ and $3.5$~N after the first tenth of the hold (Fig.~\ref{fig:profiles}(a)). On the egg, pinch feedback kept the two grippers' mean grip force below $0.5$~N, against up to $1.2$~N without feedback (Fig.~\ref{fig:profiles}(b)). The standard deviation of the force over the hold also fell, from $1.57$ to $0.93$~N on the vase and from $0.39$ to $0.14$~N on the egg with pinch feedback. In each case, $9$ of $10$ participants were lower ($p = 0.006$; Fig.~\ref{fig:study}(d)). A trial's position in the session had no significant effect on force levels or peaks in a regression on condition and participant ($p \geq 0.19$).

\subsubsection{Successful demonstrations} %
Successes numbered $35/50$ (N) and $39/49$ (I) on the vase, and $20/49$ (N), $26/50$ (P), and $14/49$ (B) on the egg. Those whose 95th-percentile force also stayed below half the crush force rose from $4$ to $22$ on the vase ($p < 0.001$) and from $5$ to $18$ on the egg with pinch feedback ($p = 0.004$), as with cutoffs of $0.4$ and $0.6$. Within the successful trials, inter-hand feedback lowered the internal force on the vase from a median of $5.17$ to $2.88$~N ($10/10$, $p = 0.002$). With both channels, fewer egg trials succeeded than with pinch feedback alone ($p = 0.012$). Neither single channel changed success significantly, but each raised several times over the number of successful demonstrations that stayed below half the crush force.

\section{Discussion and Conclusion}
\label{sec:discussion}

Without feedback, operators kept squeezing the vase harder after it was already held (Fig.~\ref{fig:profiles}(a)), and this extra force remained in the successful demonstrations. A data set filtered by outcome would keep it, and a policy trained on it could learn it~\cite{li2023immersive}. Because every demonstration records the force, the data can instead be filtered by the margin to the crush force.

On the egg, adding the inter-hand channel to pinch feedback cost hand-offs, mostly to grip crushes before them ($9$ of $49$ trials, against $1$ of $50$). %
In six of the nine, the inter-hand channel rendered under $0.2$~N, below its smallest output (Section~\ref{sec:characterization}), just before the crush. Seven came in a participant's first egg block, which was the block with both channels for five of the ten. Grip crushes were more common in first egg blocks, but with both channels they stayed more common in later ones too ($5$ of $24$ trials, against $1$ of $40$ with pinch feedback). The study ran in simulation, with ground-truth contact force and identical conditions for every participant. %
On a physical robot, force sensors would measure the contact force, and their noise and delay were not tested. The operators were new to the device, with one practice attempt per block, so the lower force needed no training. The egg's gains were set from its known crush force. Vertical position is double-integrated from accelerations and horizontal translation is not tracked, which is why both tasks used grasps along one axis. Because each gripper kept its start orientation, the orientation mapping was not tested. Force is rendered open-loop from a static calibration. Vibration cues of a robot's internal force lowered it by a similar share~\cite{murphy2025antagonistic}, and the study did not compare PHABS with such cues. %

PHABS was made to be held, but every session ran at a desk, with the device connected to the host computer by USB and to a $12$~V supply. Use away from the desk would need a battery and a small onboard computer. The rail also couples the hands, so their relative motion is limited to a change in separation and the rotation of each pincher. This suits holding one object between the hands, but not tasks in which the hands move independently.

PHABS shows that the squeeze between two robot grippers can be rendered as a force between the operator's hands by a device the operator simply holds, with no table or worn frame. In a study with ten operators, each channel lowered the force in the demonstrations recorded on the task built around it and kept more of the successful ones below half the force that breaks the object, although adding the inter-hand channel to pinch feedback on the egg cost hand-offs. With a physical follower and onboard power, the same device could record bimanual demonstrations, and the force in them, wherever the robot works.

\section*{ACKNOWLEDGMENT}
The authors thank the study participants, and Emma Rayn, William Harris and Lucas Yager, who worked on the class version of PHABS. Claude was used to help write the code and the analysis and plotting scripts and to edit text, all of which the authors reviewed and are responsible for.

{\footnotesize
\bibliographystyle{ieeetr}
\bibliography{refs}
}

\end{document}